\documentclass[twocolumn]{cinc}
\usepackage[T1]{fontenc}
\usepackage{graphicx}
\usepackage{amssymb}
\usepackage{hyperref}
\usepackage{amsmath}
\usepackage{float}

\makeatletter
\newcount\cinc@breakref
\newcommand{\breakbeforeref}[1]{\global\cinc@breakref=#1\relax}
\let\cinc@orig@bibitem\bibitem
\renewcommand{\bibitem}{\ifnum\numexpr\value{enumi}+1\relax=\cinc@breakref\newpage\fi\cinc@orig@bibitem}
\makeatother

\begin{document}
\bibliographystyle{cinc}

\title{Hierarchically Gated Spiking Neural Networks for Interpretable Arrhythmia Detection}

\author{Rahul Pemmaraju$^{1,2}$, Anshul Voleti$^{2}$, Aaron D Milstein$^{2,3}$ \\
\ \\
 $^1$ Molecular Biosciences Graduate Program, Rutgers University, Piscataway, NJ, USA \\
$^2$ Center for Advanced Biotechnology and Medicine, Rutgers University, Piscataway, NJ, USA\\
$^3$ Department of Neuroscience and Cell Biology, Rutgers University, Piscataway, NJ, USA  }

\maketitle

\begin{abstract}
    While deep learning algorithms have achieved impressive performance for automatic arrhythmia detection, they typically require significant computational resources, making them infeasible for continuous on-device monitoring. In this work we introduce a neuromorphic architecture, a hierarchically-gated recurrent spiking neural network (HG-RSNN), whose learnable gates allow information to flow selectively between layers, enabling the extraction of multi-timescale features. Visualization of gate activity across time highlights important regions of ECG waveforms, providing a method for interpreting model activity. On a binary arrhythmia detection task using the MIT-BIH Arrhythmia Database, our model achieves an average area under the receiver-operator curve of $0.914$, an improvement of $+0.036$ over a standard recurrent SNN, while requiring approximately $6 \times$ less energy. HG-RSNN performs comparably to non-spiking baselines while using $2\text{--}4 \times$ fewer parameters and $40\text{--}240 \times$ less estimated energy. We further show that HG-RSNN can be trained using a variant of eligibility propagation, a biologically-plausible and memory-efficient approximation of backpropagation through time, with marginal loss in performance while requiring $13.5 \times$ less memory, indicating its potential for on-device learning.
\end{abstract}

\section{Introduction}
Cardiac arrhythmias pose a significant health burden worldwide, potentially increasing the risk of major cardiovascular disease. Since many arrhythmias present intermittently, long-term ambulatory electrocardiography (ECG) monitoring is often required for diagnosis \cite{Nagpal2024-nd}. Arrhythmia detection from long-term ECG can be a difficult task as it requires manually reviewing and annotating hours of recordings. Deep learning algorithms have shown impressive performance for automatic arrhythmia classification from ECG \cite{Xiao2023-lq}, but often require significant energy and computational resources, making them infeasible for continuous on-device monitoring. As ``black box" models, DNNs also often lack interpretability, leading  to concerns over widespread adoption for healthcare applications.

To address these limitations, we propose a hier\-arch\-ic\-al\-ly-gated recurrent spiking neural network (HG-RSNN) for interpretable, power-efficient arrhythmia detection. Spiking neural networks (SNNs) are biologically-inspired neural networks that have shown promising performance across various domains \cite{Yamazaki2022-lp, kovacs2022}. By replacing real-valued layer activations with binary spikes, SNNs can provide significant energy efficiency benefits when deployed on event-driven neuromorphic hardware \cite{Pfeiffer2018-lp}. Recurrent SNNs (RSNNs), by maintaining a hidden memory across time, are well suited for ECG analysis, but like standard RNNs often struggle to capture underlying hierarchical structure in data. Inspired by multiscale RNNs \cite{chung2017}, HG-RSNN explicitly extracts temporal and hierarchical ECG features by gating information flow between layers. We show that visualizing gating dynamics provides a natural way to interpret model activity, and that gating substantially reduces energy demands.

SNNs are typically trained using backpropagation through time (BPTT), a memory-intensive algorithm that requires storing network activity across timesteps. Eligibility propagation (e-prop) is an online approximation of BPTT that instead condenses past activity into constant-memory eligibility traces \cite{Bellec2020-ob}. Previous work used e-prop to train a standard SNN directly on-device for arrhythmia detection \cite{Mao2025-ec}. Here we show that an HG-RSNN can also learn effectively when trained with e-prop.

\section{Methods}

\subsection{HG-RSNN Architecture}
\begin{figure}[t]
\includegraphics[width=7.5cm]{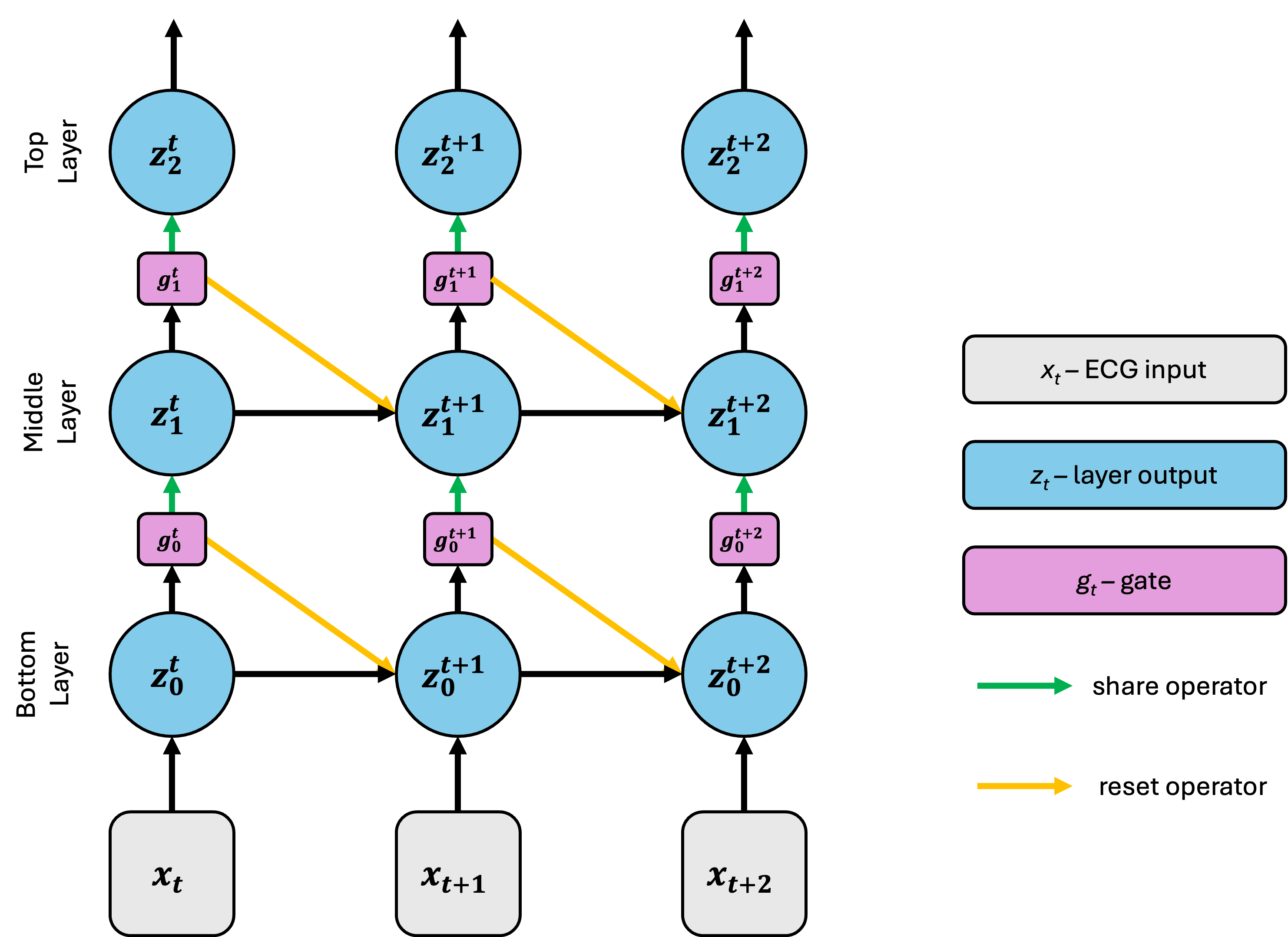}
\caption{HG-RSNN architecture unrolled over several timesteps. Information is passed between layers through learnable gates.}
\label{FIGURA1}
\end{figure}

Our model consists of three layers of leaky integrate-and-fire (LIF) neurons augmented with learnable ``sharing gates". Gates separate local processing from feature sharing between layers, which can allow layers to separately process data at different timescales before sharing only condensed history vectors. The model architecture is shown in Figure \ref{FIGURA1}. The bottom layer ($l=0$) receives ungated bottom-up input for continuous sensory integration, while the middle ($l=1$) and top ($l=2$) layers receive gated bottom-up input. Hidden states in bottom and middle layers are reset after gates are opened. No hidden state resetting occurs in the top layer so that it can provide a complete summary of high-level features.

Let $x^t$ be the input at time $t$; $v_l^t, z_l^t \in \mathbb{R}^{\mathrm{h_l}}$ the voltage and output spikes in layer $l$; $g_l^t$ a binary gate; $\alpha$ a voltage decay parameter; $v_{\text{thresh}}$ a threshold voltage; $H$ the Heaviside step function; $\sigma$ the sigmoid function; $B \in \mathbb{R}^{\mathrm{h_l} \times \mathrm{h_{l-1}}}$ the bottom-up weights, $W \in \mathbb{R}^{\mathrm{h_l} \times \mathrm{h_l}}$ the recurrent weights, and $G \in \mathbb{R}^{\mathrm{h_l} \times 1}$  the gate weights for each layer, with diagonals of $W$ masked to prevent autapses. Voltage updates consist of local recurrent processing (${v_{\text{rec}}}_l^t$), input integration, and voltage resetting.
\begin{align*}
{v_{\text{rec}}}_l^t &= \alpha v_l^{t-1} + z_l^{t-1} W^{\mathsf T} \\
v_0^t &= (1-g_0^{t-1}){v_{\text{rec}}}_0^t + x^t B^{\mathsf T} - v_{\text{thresh}} z_0^{t-1} \\
v_1^t &= (1-g_1^{t-1}){v_{\text{rec}}}_1^t + g_0^t z_0 B^{\mathsf T} - v_{\text{thresh}} z_1^{t-1} \\
v_2^t &= {v_{\text{rec}}}_2^t + g_1^t z_1^t B^{\mathsf T} - v_{\text{thresh}} z_2^{t-1} \\
z_l^t &= H(v_l^t - v_{\text{thresh}}), \qquad g_l^t = H(\sigma(z_l^t G) - 0.5)
\end{align*}

The Heaviside step function is trained using surrogate gradient descent using the arctan derivative \cite{neftci2019}.

\subsection{Eligibility Propagation}
E-prop approximates the error gradient $\frac{dE}{dW_{ji}}$ as
\[\frac{dE}{dW_{ji}} = \sum_t{\frac{dE^t}{dz^t_j}} \cdot \Bigg[ \frac{dz^t_j}{dW_{ji}}\Bigg] = \sum_t{\frac{dE^t}{dz^t_j}} \cdot \frac{\partial z_j^t}{\partial v^t_j} \cdot \epsilon^t_{ji}\]
where $\frac{dE^t}{dz^t_j}$ is a temporally local error gradient and $\epsilon^t_{ji}$ is an eligibility trace updated during the forward pass as

\[\epsilon^t_{ji}=\frac{\partial v_j^t}{\partial v^{t-1}_j} \cdot \epsilon^{t-1}_{ji} + \frac{\partial v_j^t}{\partial W_{ji}}\]
(see \cite{Bellec2020-ob} for a detailed derivation). We augment derivative calculations with gate values. For example, in the middle layer,
\[({\epsilon_W})^t_{ji}=\alpha(1-g^{t-1}_l) \cdot ({\epsilon_W})^{t-1}_{ji} + (1-g^{t-1}_l)({z^{t-1}_l})_i\]
\[({\epsilon_B})^t_{ji}=\alpha(1-g^{t-1}_l) \cdot ({\epsilon_B})^{t-1}_{ji} + g^{t}_{l-1}({z^{t}_{l-1}})_i\]

Gradients for gating matrix $G$ sum its direct contribution to local loss through $g^t$ and indirect contribution through $g^{t-1}$.

\section{Results}
\subsection{Dataset and Implementation Details}
We evaluated our model using the MIT-BIH Arrhythmia Database \cite{Goldberger2000-fn, Moody2001-oh}. Samples were downsampled to 180 Hz then cleaned using a high-pass Butterworth filter and powerline filter with Neurokit 2 \cite{Makowski2021-lb}. Beats were segmented from 1 s before to 0.5 s after each R peak to provide inter-beat context to the model and annotations were collapsed into normal and arrhythmic classes. The dataset was balanced to include an equal number of normal and arrhythmic examples, then split into training and testing sets using a patient-level split \cite{De_Chazal2004-dl}. The training set was further split 75:25 into training and validation sets.

Models were developed in Pytorch, using snnTorch for surrogate gradient descent \cite{eshraghian2021training}. SNNs consisted of a three-layer spiking feature extractor ($h_0=32$, $h_1=64$, $h_2=32$) and a linear readout ($h_{out}=1$). Inputs were z-score normalized Lead II recordings ($x \in \mathbb{R}^{\mathrm{270} \times \mathrm{1}}$). Models were trained with binary cross-entropy loss for 20 epochs using stochastic gradient descent. Hyperparameters were optimized using an iterative population-based search algorithm \cite{nested_repo}. All code is publicly available at \url{https://github.com/rahulpemmaraju/arrhythmia_detection}.

\subsection{Model Performance}
HG-RSNN was compared to a standard RSNN and ablations without gated state resetting (HG-RSNN $-$ F) or bottom-up gating (HG-RSNN $-$ S). We also assessed the performance of HG-RSNN trained with e-prop instead of BPTT. Table \ref{TABLE1} reports test AUROC, sensitivity, and specificity. Binary classification thresholds were chosen to minimize false positive rate on validation sets subject to a true positive rate of at least 0.9. HG-RSNN outperformed RSNN, highlighting that a combination of bottom-up gating and state resetting both contributed to effective multiscale hierarchical feature extraction.

Training HG-RSNN with BPTT required 38.4 MB to store activations for gradient computation, whereas e-prop required 2.8 MB to store eligibility traces, providing a $13.5 \times$ reduction. Unlike BPTT whose memory usage scales linearly with sequence length, e-prop requires constant memory usage. Training using e-prop (ep) led to a modest decrease in classification performance, suggesting the feasibility of memory-efficient training or fine-tuning directly on-chip.

\begin{table}[t]
\caption{Average classification performance for different SNN architectures. Average values $\pm$ standard deviation over five random initializations are reported.}
\vspace{4 mm}
\resizebox{\columnwidth}{!}{\begin{tabular}{@{}lccc@{}} \hline\hline
Model & AUROC & Sensitivity & Specificity \\ \hline
RSNN & $0.88 \pm 0.02$ & $0.93 \pm 0.03$ & $0.58 \pm 0.06$ \\
HG-RSNN$-$F & $0.78 \pm 0.17$ & $0.73 \pm 0.41$ & $0.64 \pm 0.21$ \\
HG-RSNN$-$S & $0.91 \pm 0.01$ & $0.93 \pm 0.01$ & $0.62 \pm 0.02$ \\ \hline
HG-RSNN & $0.91 \pm 0.00$ & $0.93 \pm 0.00$ & $0.65 \pm 0.02$ \\
HG-RSNN (ep) & $0.87 \pm 0.02$ & $0.92 \pm 0.03$ & $0.59 \pm 0.07$ \\ \hline\hline
\end{tabular}}
\label{TABLE1}
\end{table}

\subsection{Gate Interpretability}
\begin{figure}[t]
\includegraphics[width=7.9cm]{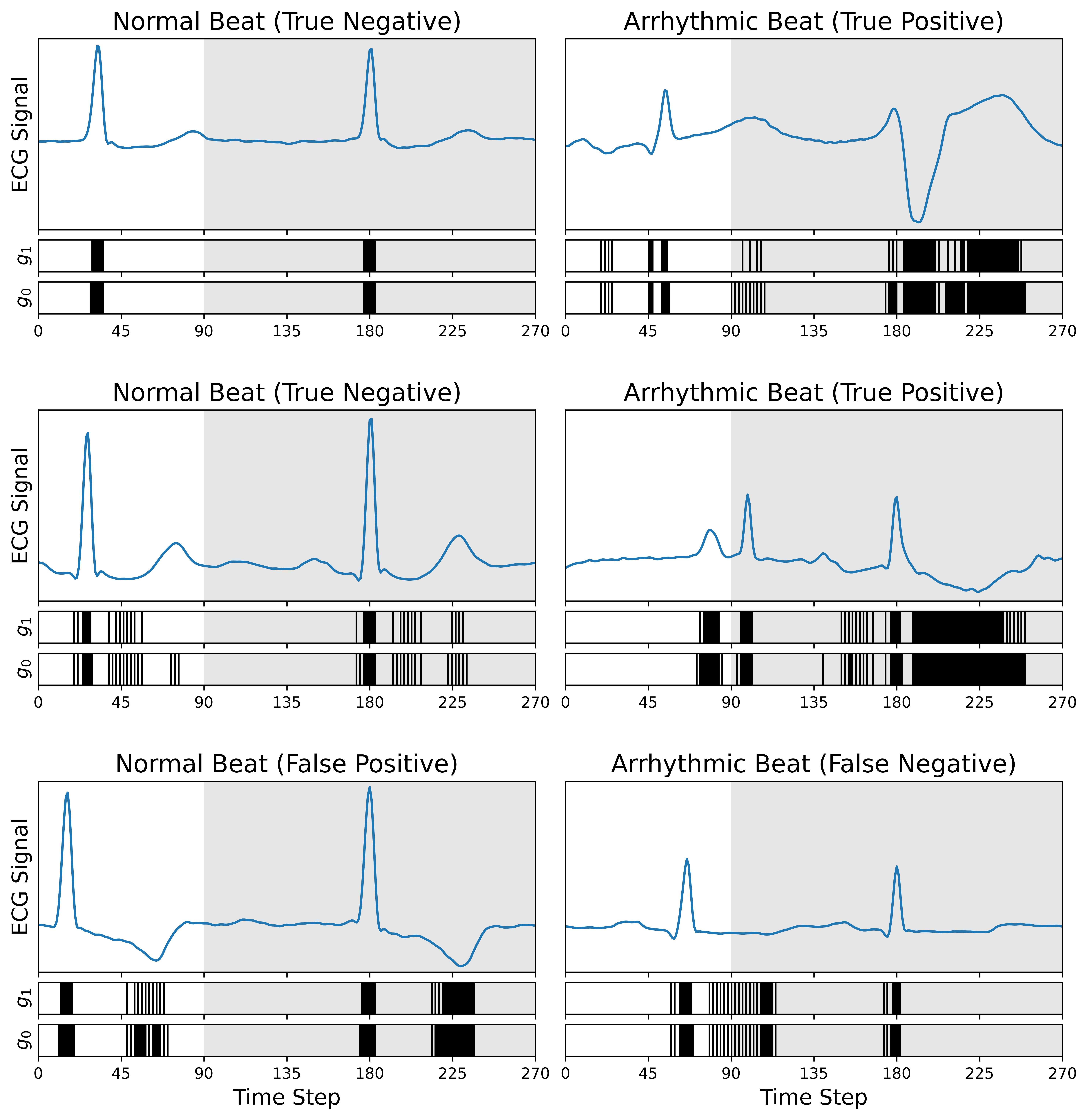}
\caption{Gating activity of a trained HG-RSNN for representative negative (left) and positive (right) examples. Gray shading marks the labeled beat window over which prediction scores are averaged. Black segments indicate timesteps where gate $g$ for layer $l$ is turned on.}
\label{FIGURA2}
\end{figure}

Figure \ref{FIGURA2} shows gate activity over time for correctly and incorrectly classified normal and arrhythmic beats. In beats predicted as normal, the gates open briefly during the QRS complex and stay mostly closed otherwise. Beats predicted as arrhythmic show long, sustained gate openings after the QRS complex. The false negative is an atrial premature beat with a normal-looking QRS complex, suggesting that the model relies on waveform morphology rather than beat timing. Across the test set, the fraction of time $g_1$ is open during a beat separates normal from arrhythmic beats on its own nearly as well as the full network (AUC 0.90 vs. 0.91), showing that gating activity directly visualizes the waveform features the network uses for classification.

\subsection{Comparison to Non-Spiking Baselines}
\begin{figure}[t]
\centering
\includegraphics[width=\columnwidth]{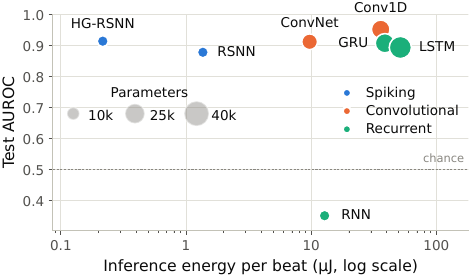}
\vspace{-5pt}
\caption{Test AUROC versus estimated inference energy per test sample. Bubble area is proportional to parameter count and color indicates model family. Values are means over five random initializations (Supplementary Table~\ref{tab:supp2}).}
\label{FIGURA3}
\end{figure}

We compared HG-RSNN to non-spiking networks commonly used for ECG analysis. Conv1D, RNN, GRU, and LSTM baselines mimic the structure, dimensionality, and inference strategy of HG-RSNN but replace the spiking feature extractor with either three dilated 1D convolutional, vanilla RNN, GRU, or LSTM layers. ConvNet uses three sequential convolution and max pooling operations followed by global average pooling and a single linear readout. All models were trained using SGD with learning rate of 0.01. Figure \ref{FIGURA3} compares spiking and non-spiking model performance, size, and estimated inference energy.

Because SNN layers communicate using binary spikes, synaptic input can be integrating with accumulate (AC) operations triggered by individual input spikes rather than with more costly multiply-accumulate (MAC) operations for every input. Gating further reduces energy demands, since bottom-up integration only occurs when $g_{l-1}^t=1$ and recurrent processing only occurs when $g_{l}^{t-1}=0$. We estimated the inference energy of both spiking and non-spiking networks by counting the number of AC and MAC used and converted them to energy estimates using per-operation estimates ~\cite{energy_estimates}.

HG-RSNN achieves an AUROC comparable to non-spiking baselines  while using $2\text{--}4\times$ fewer parameters and $40\text{--}240\times$ less energy. Furthermore, unlike recurrent models that make a prediction as each sample arrives, both Conv1D and ConvNet are acausal, making predictions only after seeing the entire ECG segment which prevents online, streaming inference.

\section{Conclusion and Future Directions}
In this work we introduced a hierarchically-gated recurrent spiking neural network for arrhythmia detection. We showed that the gating mechanism improves classification performance, reduces energy demands, and enables improved interpretability compared to a standard recurrent spiking neural network. We also demonstrated comparable performance to non-spiking networks while providing significant energy savings. We further showed how our algorithm could support direct on-chip learning through a gated variant of the eligibility propagation algorithm. Future work could include extending our algorithm to the multiclass setting on a larger, more heterogeneous dataset, and exploring how arrhythmias can be detected at the multi-beat level. Further improvements to energy efficiency may also be possible if gradient computations were replaced with alternative biologically-plausible mechanisms for multilayer credit assignment \cite{Galloni_Peddada_Chennawar_Milstein_2026}.

\section*{Acknowledgments}
We appreciated the opportunity to discuss and work out early concepts and code with students Michael Finch, Manassa Jaganath, Safa Akbar, and Veda Yakkali. Large-scale computing resources were provided by NSF-supported allotments from TACC (Frontera) and ACCESS (SDSC Expanse and PSC Bridges-2). We are grateful for funding provided by Rutgers Biomedical and Health Sciences and NIMH grant RF1MH135576.

\breakbeforeref{0}
\bibliography{refs}
\begin{correspondence}
Rahul Pemmaraju\\
679 Hoes Ln,\\
Piscataway, NJ 08854\\
rp933@rwjms.rutgers.edu
\end{correspondence}

\newpage
\onecolumn
\section*{Supplemental Materials}
\renewcommand{\thesubsection}{S.\arabic{subsection}}
\setcounter{subsection}{0}
\renewcommand{\thetable}{S\arabic{table}}
\setcounter{table}{0}

\subsection{Energy Efficiency of HG-RSNN}
Since layers in an SNN communicate using binary spikes, neural activity can be computed using Accumulate (AC) operations triggered by individual input spikes, rather than dense Multiply-Accumulate (MAC) operations at every synapse. MAC operations require roughly $5\times$ more energy than AC operations ~\cite{Yamazaki2022-lp}. Thus, SNNs can achieve energy savings by using a more energy-efficient operation and performing computations in an event-driven manner only when input spikes occur. The gating scheme used by HG-RSNN can further reduce energy demands since bottom-up input integration only occurs when $g_{l-1}^t=1$ and recurrent processing only occurs when $g_l^{t-1}=0$.

Table \ref{tab:supp1} compares the estimated inference energy of HG-RSNN with a recurrent SNN without gating (RSNN) and with two previously described ablations, HG-RSNN$-$F and HG-RSNN$-$S. For each test sample, we counted the MAC and AC operations performed during inference and converted them to energy using published estimates for each operation type ~\cite{energy_estimates}. The mean firing rate refers to the fraction of timesteps in which a neuron spiked, averaged across all neurons. The SNN/ANN ratio divides each model's energy by that of the same architecture with every synapse evaluated as a MAC. As can be seen, the gating term introduced by HG-RSNN provides both energy and performance benefits compared to its variants and a standard RSNN.

\begin{table}[htbp]
\caption{Estimated inference energy of spiking networks. Average values $\pm$ standard deviation over five random initializations are reported}
\label{tab:supp1}
\vspace{2 mm}
\centerline{\begin{tabular}{lcccc} \hline\hline
Model & AUROC & Firing rate (\%) & Energy (nJ/sample) & SNN/ANN ratio \\ \hline
RSNN          & $0.878 \pm 0.024$ & $46.8 \pm 3.4$  & $1363 \pm 77$  & $0.106 \pm 0.006$ \\
HG-RSNN$-$F   & $0.785 \pm 0.170$ & $34.4 \pm 13.4$ & $1002 \pm 390$ & $0.078 \pm 0.030$ \\
HG-RSNN$-$S   & $0.913 \pm 0.005$ & $3.7 \pm 0.6$   & $275 \pm 25$   & $0.021 \pm 0.002$ \\ \hline
HG-RSNN       & $0.914 \pm 0.003$ & $3.1 \pm 0.5$   & $216 \pm 5$    & $0.017 \pm 0.0004$ \\ \hline\hline
\end{tabular}}
\vspace{-2 mm}
\end{table}

\subsection{Comparison of HG-RSNN to Non-Spiking Baselines}
We compared the performance of HG-RSNN to various non-spiking DNNs often used for automatic ECG analysis. All baselines receive the same input as HG-RSNN and use the same hidden widths (32, 64 and 32 units) without normalization or dropout. 

We evaluated five baseline models: Conv1D, ConvNet, RNN, GRU, and LSTM. Conv1D, RNN, GRU, and LSTM share the same overall architecture as HG-RSNN, replacing its 3-layer spiking feature extractor with 3 stacked 1D convolutional layers (kernel size 7, dilations of 1, 4, and 16, with ReLU activations between layers), 3 vanilla RNN layers with Tanh activations, 3 GRU layers, or 3 unidirectional LSTM layers, respectively. Rather than a per-timestep readout, the ConvNet outputs a single prediction at the end of the sequence. It consists of 3 1D convolutional layers (kernel size 5), each followed by a ReLU activation and max pooling, with global average pooling over the full beat before a linear readout.

For models with a per-timestep readout, the final score was taken as the mean output over the labeled beat. All baselines were trained using SGD with a learning rate of 0.01 and batch size of 64 for 20 epochs using binary cross-entropy loss.

Table \ref{tab:supp2} compares HG-RSNN and RSNN with non-spiking baselines in terms of test AUROC, model size, and estimated inference energy per sample. HG-RSNN achieves an AUROC comparable to the ConvNet and GRU and higher than the LSTM and RNN, while using 2--4$\times$ fewer parameters than the convolutional and gated recurrent baselines and 40--240$\times$ less energy than the non-spiking models. Conv1D reaches the highest AUROC, but requires 166$\times$ more energy and is 2.8$\times$ larger than HG-RSNN. Moreover, unlike the recurrent networks, Conv1D and ConvNet are acausal. Each prediction depends on future samples within the input window, which prevents streaming inference. In contrast, HG-RSNN can be used for online inference since model output can be updated as each new sample arrives.

\begin{table}[H]
\caption{Comparison of HG-RSNN with non-spiking baselines. Average values $\pm$ standard deviation over five random initializations are reported. Estimated energy is reported per test sample.}
\vspace{2 mm}
\centerline{\begin{tabular}{@{}lccc@{}} \hline\hline
Model & AUROC & Parameters & Energy (nJ) \\ \hline
RNN      & $0.351 \pm 0.008$ & $10{,}305$ & $12{,}798$ \\
GRU      & $0.908 \pm 0.012$ & $30{,}849$ & $38{,}790$ \\
LSTM     & $0.894 \pm 0.009$ & $41{,}121$ & $51{,}548$ \\
Conv1D   & $0.952 \pm 0.006$ & $28{,}929$ & $35{,}929$ \\
ConvNet  & $0.912 \pm 0.002$ & $20{,}673$ & $9{,}714$ \\ \hline
RSNN     & $0.878 \pm 0.024$ & $10{,}304$ & $1{,}363 \pm 77$ \\
HG-RSNN$-$F   & $0.785 \pm 0.170$ & $10{,}400$ & $1002 \pm 390$ \\
HG-RSNN$-$S   & $0.913 \pm 0.005$ & $10{,}400$ & $275 \pm 25$  \\
HG-RSNN  & $0.914 \pm 0.003$ & $10{,}400$ & $216 \pm 5$ \\
HG-RSNN (ep)  & $0.874 \pm 0.019$ & $10{,}400$ & $285 \pm 18$ \\ \hline\hline
\end{tabular}}
\label{tab:supp2}
\end{table}

\subsection{Optimized Hyperparameters for RSNN Models}
RSNN model hyperparameters were optimized to minimize validation loss and maximize validation AUROC using an iterative population-based search algorithm \cite{nested_repo}. Optimized hyperparameters are shown in Table \ref{tab:supp3}.

\begin{table}[H]
\caption{Optimized hyperparameters for RSNN Models}
\label{tab:supp3}
\vspace{2 mm}
\centerline{\begin{tabular}{lccccc} \hline\hline
Parameter & RSNN & HG-RSNN$-$F & HG-RSNN$-$S & HG-RSNN & HG-RSNN (e-prop) \\ \hline
$\alpha_1$              & $0.557$ & $0.562$ & $0.146$ & $0.181$ & $0.114$ \\
$\alpha_2$              & $0.495$ & $0.272$ & $0.142$ & $0.468$ & $0.867$ \\
$\alpha_3$              & $0.407$ & $0.181$ & $0.101$ & $0.183$ & $0.929$ \\ \hline
$v_{\text{thresh},1}$   & $0.115$ & $0.139$ & $1.425$ & $1.738$ & $0.998$ \\
$v_{\text{thresh},2}$   & $0.130$ & $0.271$ & $1.223$ & $0.794$ & $0.235$ \\
$v_{\text{thresh},3}$   & $0.123$ & $0.267$ & $1.327$ & $1.999$ & $0.105$ \\ \hline
Learning Rate           & $0.055$ & $0.105$ & $0.304$ & $0.656$ & $0.865$ \\ 
Batch Size           & $64$ & $64$ & $64$ & $64$ & $64$ \\ \hline\hline
\end{tabular}}
\vspace{-2 mm}
\end{table}
\end{document}